\documentclass[sigconf,10pt]{acmart}
\usepackage{amsmath}
\usepackage{booktabs}
\usepackage{tabularx}
\usepackage{array}
\usepackage{graphicx}
\usepackage{algorithm,algpseudocode}

\setcopyright{none}
\acmDOI{}
\acmISBN{}
\acmYear{2027}
\acmConference[MobiSys '27]{ACM MobiSys 2027}{2027}{Ho Chi Minh City, Vietnam}
\hypersetup{hidelinks}
\ifxetex\fi

\title[ViRAN]{ViRAN: Coordinating Task-Aware Video Delivery and RAN Capacity Control}
\author{Zhaoyang Li, Zihan Chen and Qianqian Yang}

\affiliation{%
  \institution{College of Information Science and Electronic Engineering, Zhejiang University}
  \city{Hangzhou}
  \country{China}
}

\email{\{zhaoyangli, zihanchen23, qianqianyang20\}@zju.edu.cn}

\begin{document}
\begin{abstract}

Emerging applications such as edge-assisted perception, remote inspection, and human–robot collaboration require video evidence tailored to specific tasks. Although task-aware video processing can reduce transmission volume, payload size alone does not reveal which portions of a transfer are sufficient for task completion or when additional radio capacity can be released. To address these limitations, we propose ViRAN, a video communication system that connects task-aware content selection with radio access network (RAN) capacity control through explicit evidence delivery requirements. For videos available before transmission, a vision-language agent identifies task-relevant objects and selectively preserves surrounding scene context under a byte budget. An evidence-aware controller combines application-provided requirements with transmission progress and network measurements to coordinate cell activation, deactivation, and background-UE handovers. Experiments on 80 MeViS requests, all judged satisfied
by the receiver-side VLM using full videos, show that
ViRAN reduces the encoded video size by 68.04\% while
maintaining a task satisfaction rate of 91.25\%.
On a physical two-cell 5G testbed, ViRAN achieves
86.25\% task satisfaction under a 2.5~s single-cell
delivery deadline and reduces mean burst latency by
58.1\% relative to full-video transmission. In dual-cell
experiments under a 3.6~s delivery deadline, ViRAN
improves task satisfaction by 67.50 percentage points
over full-video transmission with byte-based capacity
control, without activating the capacity cell.

\end{abstract}
\maketitle

\section{INTRODUCTION}
\label{sec:intro}

Recent advances in artificial intelligence (AI) are reshaping wireless video communication, as transmitted video increasingly supports perception, reasoning, and decision-making in applications such as edge-assisted perception, remote inspection, and human--robot collaboration~\cite{holoassist,palme}. Unlike conventional video services, which primarily prioritize visual reconstruction quality, these applications often need only the visual evidence relevant to a specific task~\cite{shao_task,accmpeg}. For example, determining whether a cart has passed behind a worker requires observing both objects and their relative motion over time, whereas identifying the cart may require little surrounding context. Task intent therefore determines which objects, contextual cues, and temporal observations must be preserved. Together with application-specified deadlines, these evidence requirements determine the volume and urgency of data that must be delivered.

Existing approaches address parts of this problem. Conventional video codecs exploit spatial and temporal redundancy without explicitly accounting for task-specific semantic requirements~\cite{h264}, while task-aware video analytics methods reduce communication through selective transmission and encoding~\cite{accmpeg}. Learning-based semantic communication methods can further optimize source and channel coding jointly, but their reliance on matched learned encoders and decoders complicates deployment over existing wireless infrastructure~\cite{deepwive}. Meanwhile, application-aware RAN control incorporates service requirements into resource allocation~\cite{arma}. However, payload size and delivery deadlines alone do not specify which portions of a video transfer are sufficient for task completion. Without this information, a controller may provision capacity for supplementary content or retain additional resources after the required evidence has arrived. This motivates an explicit interface through which applications expose task evidence requirements to RAN capacity control.

Realizing this interface requires addressing two complementary challenges. The first is determining which visual content must be preserved under a limited byte budget. Recent vision-language models (VLMs) can interpret object attributes, actions, and relationships~\cite{videollava}, and VLM-based grounding and tracking methods can identify task-relevant objects from natural-language instructions~\cite{rel_videolisa,rel_sa2va,rel_agentrvos}. However, accurate object localization does not establish whether the retained content is sufficient for the task. Removing surrounding objects or scene cues can make a correctly localized target ambiguous, while retaining all context can substantially increase the encoded payload. A task-driven sender must therefore assess which contextual cues remain necessary after compression and selectively preserve them within the available byte budget.

The second challenge is translating task evidence requirements into timely capacity-control decisions. The complete encoded payload may exceed the amount of data needed to answer a request, and the remaining evidence demand changes as transmission proceeds. A controller must distinguish required evidence from supplementary content and update its capacity decisions accordingly. Moreover, cell activation and UE handover incur delays that may exceed an individual transfer’s delivery window. Capacity provisioning must therefore account for announced release times, delivery deadlines, network conditions, and actuation delays. During transmission, the controller must also distinguish successful receipt of the specified evidence from successful receiver-side task execution: the former determines whether the delivery requirement has been met, while the latter depends on the receiver’s interpretation of that evidence.

To address these challenges, we propose \textbf{ViRAN}, a task-driven video communication system that connects semantic content selection with RAN capacity control through explicit task evidence requirements. ViRAN targets uploads for which the sender can inspect the source video and task intent before transmission. It comprises two core mechanisms: task intent-guided video context adaptation and task evidence-driven RAN scheduling. The first employs a vision-language agent to identify target and reference objects and compare decoded video candidates that preserve different amounts of surrounding scene context. Guided by task intent and historical experience, it selects context-preserving representations under a byte budget using standard video encoding.

The second mechanism controls RAN capacity using application provided information about the required video evidence, its size, and its release time and deadline. The controller combines this information with transmission progress and network conditions to coordinate cell activation, deactivation, and background-UE handovers. Advance workload announcements help account for activation and handover delays, while receiver feedback enables early resource release when the coverage cell can serve the remaining demand. ViRAN uses existing base-station management interfaces without modifying the 5G user plane. The main contributions of this
paper are summarized as follows:

\begin{itemize}

\item We propose ViRAN, a task-driven video communication system that exposes task evidence requirements to RAN capacity control. Its application–RAN interface enables resource decisions based on remaining evidence demand rather than complete transfer size, while supporting standard video codecs and an unchanged 5G user plane.

\item We introduce a task intent-guided video context adaptation
method that employs a vision-language agent to identify
and track task-relevant objects and assess the importance
of their surrounding scene context. The method uses task
intent and historical experience to select between
foreground-only and context-preserving representations
under an aggregate byte budget.

\item We develop a task evidence-driven RAN scheduling mechanism that estimates remaining delivery demand from task manifests, transmission progress, and receiver receipts. It prioritizes evidence delivery and dynamically controls cell activation, deactivation, and UE handovers according to network conditions, enabling early release of additional radio resources based on evidence delivery status.

\item We implement and evaluate ViRAN on a physical
two-cell 5G testbed with two commercial CPEs.
On the MeViS dataset, ViRAN reduces the encoded video
payload by 68.04\% relative to the full-video baseline
while achieving a task satisfaction rate of 91.25\%.
In segment-level experiments, it reduces mean evidence
delivery latency and capacity-cell active time by
51.7\% and 66.5\%, respectively, relative to
byte-based provisioning.
\end{itemize}

\section{BACKGROUND AND MOTIVATION}
\label{sec:motivation}

Through empirical measurements, we examine two key
challenges in task-oriented video communication:
assessing the task-dependent value of scene context
under a limited communication budget and characterizing
task-dependent radio resource demand for timely
evidence delivery.

\subsection{Task-Dependent Value of Scene Context}

\begin{figure}[t]
  \centering
  \includegraphics[width=0.88\columnwidth]{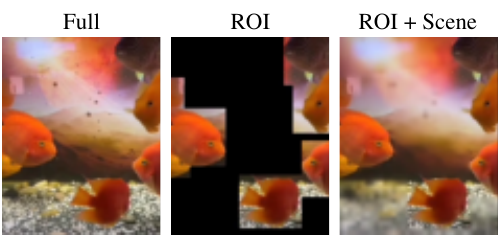}
  \caption{Effect of scene context on visual grounding
  for the task intent \emph{the dark fish above}. ROI
  and ROI+Scene preserve identical foreground regions
  but differ in their surrounding scene context.}
  \Description{Three frames show the same aquarium
  scene from Full, ROI, and ROI plus Scene. ROI retains
  isolated foreground regions, while ROI plus Scene
  preserves the surrounding aquarium at reduced
  resolution.}
  \label{fig:case}
\end{figure}

Unlike conventional video services that emphasize visual
reconstruction quality, task-oriented applications require
visual information relevant to task intent. Existing video
analytics methods reduce transmission overhead through
frame filtering and region-of-interest (ROI)
transmission~\cite{reducto,dds,earmapping}. However,
identifying task-relevant objects alone may be insufficient,
since their identities, actions, and relationships often
depend on surrounding scene context.
Figure~\ref{fig:case} illustrates this issue using a
representative request from MeViS~\cite{mevis}, which
requires identifying the dark fish above another fish.
ROI and ROI+Scene preserve identical foreground regions,
but ROI removes the surrounding scene while ROI+Scene
retains it at a reduced resolution. Despite preserving
the same foreground, the receiver fails to complete
the task using ROI but succeeds using ROI+Scene.
A separate visual grounding evaluation shows that
retaining scene context improves the bounding box
intersection over union (IoU) from 2.98\% to 65.56\%
and the mask IoU from 0.02\% to 65.09\%. In this example,
the surrounding scene provides spatial cues necessary
to distinguish the target fish. Such contextual
information, however, may be less important for tasks
concerned only with object appearance. Since retaining
scene context can increase the encoded video size,
the challenge lies in assessing its semantic value
according to task intent and determining which contextual
information to preserve under a limited communication budget.

\subsection{Task-Dependent Radio Resource Demand}
\begin{table}[t]
\centering
\caption{Evidence delivery latency and radio resource usage
under 68~Mb/s competing uplink traffic and a 4.8~s
deadline. Capacity-cell active times and handover
counts follow the Snapshot/Temporal order.}
\label{tab:motivation_5g}
\footnotesize
\renewcommand{\arraystretch}{0.92}
\setlength{\tabcolsep}{3.2pt}
\resizebox{\columnwidth}{!}{%
\begin{tabular}{@{}lrrrr@{}}
\toprule
RAN Policy & Snap. Lat. (s) & Temp. Lat. (s)
& PCI~216 (s) & Handovers \\
\midrule
FixedCoverage  & 1.28  & 6.00  & 0.0 / 0.0   & 0 / 0 \\
LoadOnly       & 2.48  & 7.44  & 0.0 / 0.0   & 0 / 0 \\
BytesOnly      & 11.51 & 30.13 & 59.6 / 60.6 & 2 / 2 \\
Evidence-Aware & 1.44  & 4.17  & 0.0 / 0.0   & 0 / 0 \\
\bottomrule
\end{tabular}%
}
\end{table}
Task-dependent visual evidence requirements also affect
the radio resources needed for timely delivery. Object
identification may require a single video segment,
whereas understanding object interactions may require
multiple temporally related segments. Conventional RAN
control relies on network load or traffic volume,
neither of which captures task-specific evidence demand.
To examine this limitation, we conduct measurements on
a two-cell 5G standalone testbed. A foreground UE uploads
a four-clip H.264/AVC video (7.2~MB), while a background
UE generates 68~Mb/s of competing uplink UDP traffic
on the coverage cell. Under a common 4.8~s deadline,
\textit{Snapshot} requires any single clip (1.8~MB),
whereas \textit{Temporal} requires three ordered action
clips (5.4~MB). Table~\ref{tab:motivation_5g} compares evidence delivery
latency and radio resource usage. Both
\textit{FixedCoverage} and \textit{LoadOnly} transmit clips
chronologically, delaying required action clips for
\textit{Temporal} with a non-essential opening clip.
Their latencies of 6.00 and 7.44~s both exceed the
deadline. Moreover, under sustained uplink traffic,
\textit{LoadOnly} takes an average of 72.6~s to offload
traffic due to monitoring and reconfiguration delays,
limiting reactive control for short-deadline tasks. Advance knowledge of transmission demands enables
capacity provisioning before video release, but total
video size may overestimate task-specific demand.
\textit{BytesOnly} keeps the capacity cell active for
approximately 60~s with two handovers per task.
Under co-channel operation on band n78, cell activation
is accompanied by a foreground SINR decrease from
36.5 to 13.0~dB, and neither task meets its deadline.
In contrast, prioritizing required clips and provisioning
capacity according to evidence demand allows both tasks
to meet their deadlines without activating the capacity
cell. These results motivate capacity control that accounts
for task-specific evidence requirements, network
conditions, and control delays, rather than relying
solely on network load or total video size.

\section{SYSTEM DESIGN}
\label{sec:design}

\begin{figure*}[t]
  \centering
  \includegraphics[width=0.88\textwidth]{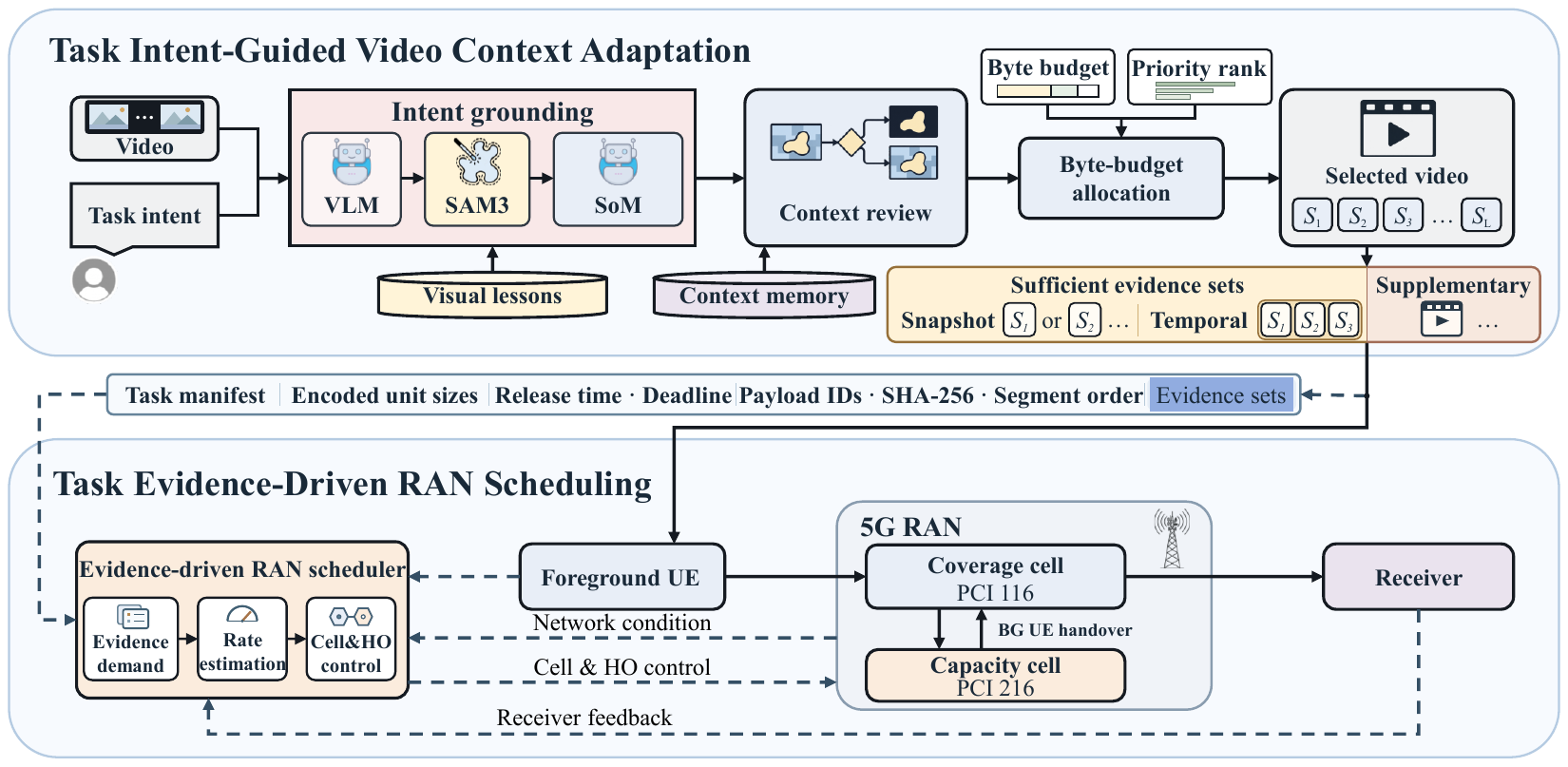}
  \caption{Overview of the ViRAN architecture.}
  \Description{The sender processes the video according
  to task intent and provides task evidence requirements
  to the RAN scheduler. The scheduler controls the
  capacity cell and background UE association according
  to task requirements and network conditions.}
  \label{fig:architecture}
\end{figure*}

\subsection{Design Overview}
\label{sec:overview}

Figure~\ref{fig:architecture} shows the architecture of
ViRAN. The RAN comprises an always-active coverage cell
and an on-demand capacity cell. We distinguish between
foreground user equipment (UEs) transmitting task-related
videos and background UEs generating competing traffic.
Additional capacity is provisioned by offloading background
UEs to the capacity cell while foreground UEs remain on
the coverage cell. For request $i$, let $V_i$ denote the source video
and $I_i$ the natural-language task intent.
Given $(V_i,I_i)$, task intent-guided video context
adaptation employs a vision-language agent to identify
task-relevant objects and assess the need for surrounding
scene context, producing an H.264/AVC encoded video
$\hat{V}_i$ under a byte budget. The application separately
specifies sufficient evidence sets over its transmission
units. The sender conveys these sets, encoded unit sizes,
and delivery timing to the RAN scheduler through a task
manifest over a separate control interface. The sender
prioritizes required evidence, while task evidence-driven
RAN scheduling estimates its transmission demand and
coordinates capacity-cell activation and background-UE
handovers based on network conditions. During transmission
over the existing 5G user plane, receiver feedback updates
the remaining evidence demand, enabling resource release.
The receiver assesses whether the delivered video provides
sufficient visual evidence for $I_i$.

\subsection{Task Intent-Guided Video Context Adaptation}
\label{sec:video_adaptation}

\begin{figure*}[t]
  \centering
  \includegraphics[width=0.88\textwidth]{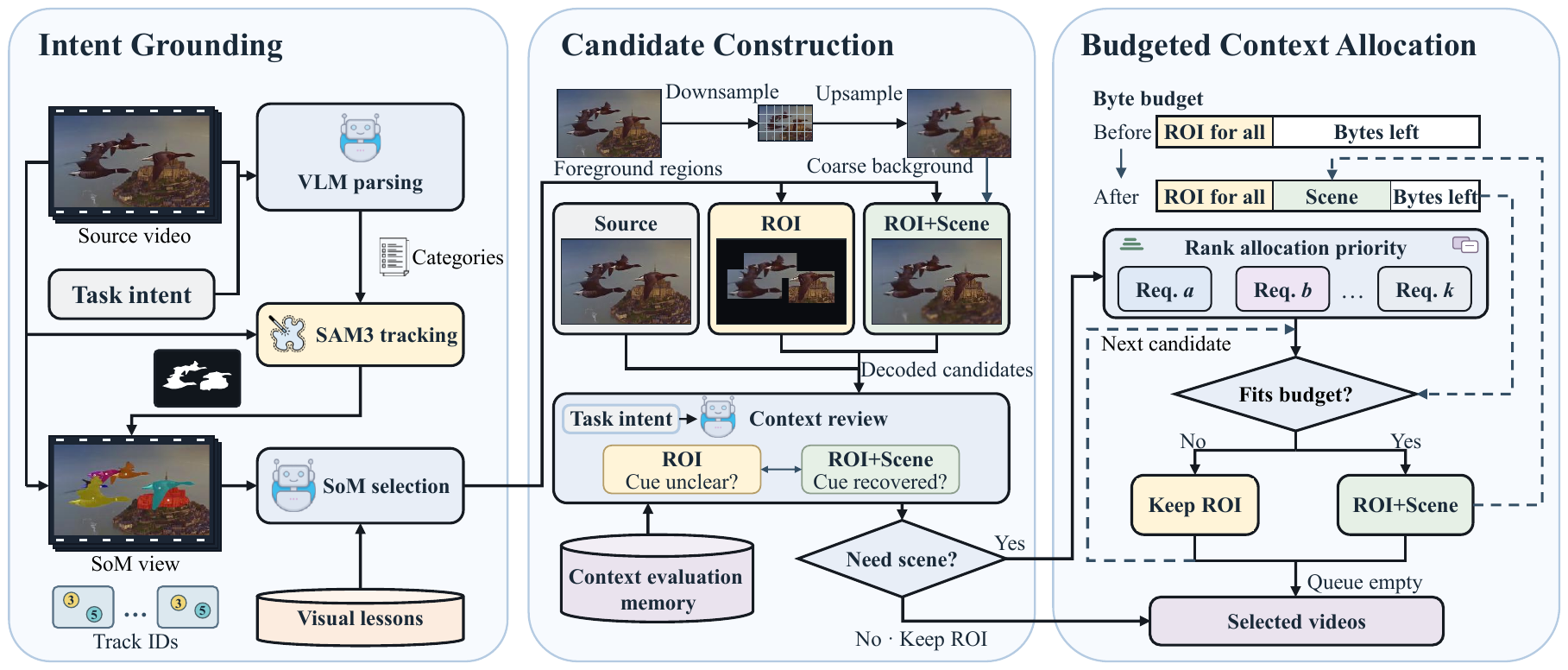}
  \caption{Task intent-guided video context
adaptation.}
  \Description{The video processing pipeline consists
  of task intent grounding, video candidate construction
  and context review, and context allocation under a
  byte budget.}
  \label{fig:video_pipeline}
\end{figure*}

Given a predefined batch of $N$ video requests
$\{(V_i,I_i)\}_{i=1}^{N}$ and a configured byte budget
ratio $\rho$, task intent-guided video context adaptation
generates encoded videos $\{\hat{V}_i\}_{i=1}^{N}$ that
selectively preserve task-relevant objects and scene context.
As shown in Figure~\ref{fig:video_pipeline},
\textit{intent grounding} identifies and tracks
task-relevant objects, \textit{candidate construction}
generates video candidates and assesses context necessity,
and \textit{budgeted context allocation} selects
representations across requests.

\subsubsection{Intent Grounding}

Intent grounding associates task intents with object
trajectories, distinguishing target objects directly
concerned by the task from reference objects needed
for their interpretation. Given $I_i$ and uniformly
sampled frames from $V_i$, VLM
identifies candidate categories for both types of objects.
SAM3~\cite{sam3} tracks instances of these categories
across all source frames. Following Set-of-Mark
prompting~\cite{som}, the VLM selects target and
reference trajectories using temporally ordered frames,
synchronized object crops, and track visibility intervals.

To identify overlooked objects, the VLM reviews the
initial foreground regions against corresponding source
frames and existing trajectory candidates. The review
is guided by visual lessons distilled from paired full
and delivered frames and receiver judgments. Each lesson
records a visual cue, an observation, and a conditional
check. Given $I_i$, ViRAN retrieves valid, non-abstaining
lessons through BM25 matching against historical task
descriptions. The VLM performs a single review. The final target set
combines the initial and reviewed target tracks, while
reference tracks are taken from the reviewed selection
excluding those in the target set. An invalid initial
response yields empty selections, whereas an invalid
review retains the initial selections.

Let $\mathcal{T}_i$ denote the final set of target
and reference trajectories. The foreground region
in frame $n$ is
\begin{equation}
    F_{i,n} =
    \bigcup_{\tau\in\mathcal{T}_i}
    \operatorname{Box}(\tau,n),
    \label{eq:foreground}
\end{equation}
where $\operatorname{Box}(\tau,n)$ denotes the pixels
within the tight bounding box of trajectory $\tau$
in frame $n$, or the empty set when the object is absent.
An empty $\mathcal{T}_i$ yields an empty foreground.
Pixels within $F_{i,n}$ retain their source values
at the encoding resolution.

\subsubsection{Candidate Construction}

Based on $F_{i,n}$, ViRAN constructs two video
representations with identical foreground regions.
The region-of-interest (ROI) candidate replaces
background pixels with black, whereas ROI+Scene
retains coarse scene context by downsampling the
non-padding image region of each frame to one eighth
in each dimension and upsampling it before restoring
the foreground. Both candidates use identical
H.264/AVC settings, yielding $\hat{V}_i^R$ and
$\hat{V}_i^C$.

Given $I_i$, the VLM compares temporally aligned
decoded frames from the full video and both candidates,
returning a context recommendation with a visual
rationale. ROI+Scene is recommended only when it
clarifies task-relevant cues missing or ambiguous
in ROI. Otherwise, ROI remains the default recommendation,
including when neither candidate resolves the cues
or the response is invalid. Candidate decoding failures
abort the comparison.

Context evaluation memory stores visual cues,
observations, and advice distilled from decoded
video comparisons and receiver judgments. Only valid
entries recommending ROI or ROI+Scene are retained.
Given $I_i$, ViRAN retrieves the most relevant entry
from another source video using the mean of the
MiniLM cosine similarities between $I_i$ and the
entry's task description and visual cue. The VLM
assesses the retrieved advice against the current
frames. The resulting recommendation, encoded sizes,
and retrieval similarity $s_i$, set to zero without
a match, guide context allocation.

\subsubsection{Budgeted Context Allocation}

Let $b_i^F$, $b_i^R$, and $b_i^C$ denote the encoded
sizes of the full video, ROI, and ROI+Scene for
request $i$. Given a configured byte budget ratio
$\rho\in(0,1]$, ViRAN initializes all requests with ROI
and computes the aggregate and remaining budgets as
\begin{align}
    B &= \left\lfloor
    \rho\sum_{i=1}^{N}b_i^F\right\rfloor,
    \label{eq:budget}\\
    B_{\mathrm{rem}} &= B-\sum_{i=1}^{N}b_i^R.
    \label{eq:remaining_budget}
\end{align}

For each request, the additional byte cost of retaining
scene context is
\begin{equation}
    \Delta_i=b_i^C-b_i^R.
    \label{eq:context_cost}
\end{equation}
The allocation requires valid encodes,
$B_{\mathrm{rem}}\geq0$, and $\Delta_i>0$ for all
VLM-recommended context additions; otherwise, the
batch is rejected. Each recommended addition is
assigned a priority
\begin{equation}
    p_i=\frac{1+s_i}{\Delta_i},
    \label{eq:priority}
\end{equation}
where $s_i$ is the retrieval similarity defined in
candidate construction. This heuristic favors low-cost
context additions while weighting their priority by
historical relevance. The unit offset preserves a
baseline priority of $1/\Delta_i$ without a memory match.

Starting with $x_i=0$, ViRAN considers recommended
additions in descending order of $p_i$, breaking
ties by ascending request ID. If
$\Delta_i\leq B_{\mathrm{rem}}$, it sets $x_i=1$ and
updates $B_{\mathrm{rem}}\leftarrow
B_{\mathrm{rem}}-\Delta_i$; otherwise, it skips the
candidate and continues. The selected representation
for request $i$ is
\begin{equation}
    \hat{V}_i =
    \begin{cases}
        \hat{V}_i^C, & x_i=1,\\
        \hat{V}_i^R, & x_i=0,
    \end{cases}
    \label{eq:video_output}
\end{equation}
and the resulting allocation satisfies
\begin{equation}
    \sum_{i=1}^{N}(b_i^R+x_i\Delta_i)\leq B.
    \label{eq:budget_feasibility}
\end{equation}

\begin{figure*}[t]
  \centering
  \includegraphics[width=0.88\textwidth]{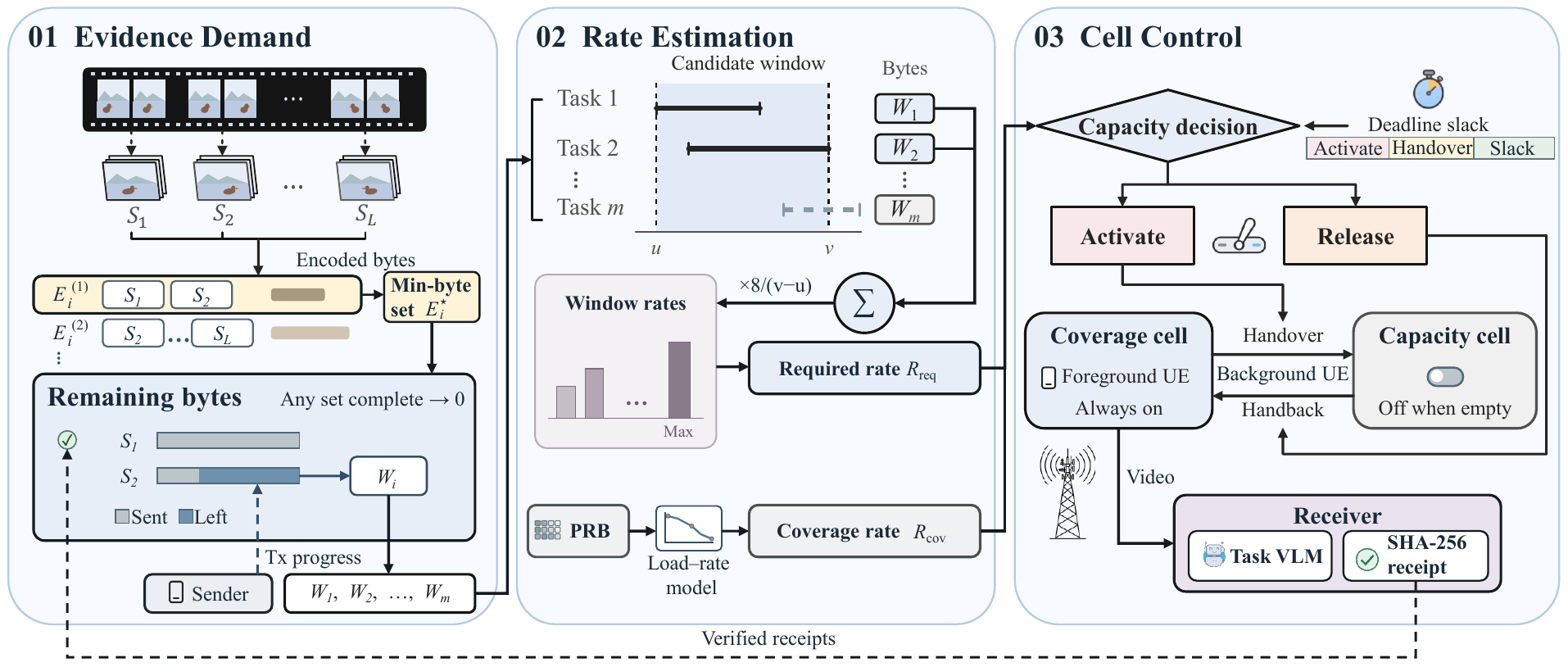}
  \caption{Task evidence-driven RAN scheduling.}
  \Description{The RAN scheduling pipeline models task
  evidence demand, estimates required and available uplink
  rates, and controls capacity-cell activation, UE handover,
  and feedback-driven resource release.}
  \label{fig:ran_pipeline}
\end{figure*}
\subsection{Task Evidence-Driven RAN Scheduling}
\label{sec:ran_scheduling}

Task evidence-driven RAN scheduling adapts radio
resources to the delivery requirements of encoded
videos. As shown in Figure~\ref{fig:ran_pipeline},
\textit{evidence modeling and prioritization} describes
the required transmission units and their delivery order,
\textit{capacity provisioning} determines the need for
additional radio capacity, and
\textit{feedback-driven resource release} adjusts capacity
according to confirmed evidence delivery and remaining
transmission demand.

\subsubsection{Evidence Modeling and Prioritization}

Task evidence refers to the visual information required
to satisfy a given task intent. Such evidence may be
contained in one video segment or distributed across
multiple segments. Let
$\mathcal{S}_i=\{S_{i,1},\ldots,S_{i,L_i}\}$ denote the
$L_i$ transmission units of encoded video $\hat{V}_i$.
The application specifies $K_i$ sufficient alternatives
for task intent $I_i$:
\begin{equation}
    \mathcal{E}_i =
    \{E_i^{(1)},\ldots,E_i^{(K_i)}\},
    \qquad E_i^{(k)}\subseteq\mathcal{S}_i,
    \label{eq:evidence_sets}
\end{equation}
where each $E_i^{(k)}$ represents a sufficient set
of transmission units. For example, identifying an
object's appearance may require any single segment,
whereas interpreting its motion may require multiple
segments. For full-file delivery, $L_i=1$,
$S_{i,1}=\hat{V}_i$, and
$\mathcal{E}_i=\{\{S_{i,1}\}\}$.

The task manifest specifies evidence sets, transmission
units, encoded sizes, and delivery timing. The controller
derives the planned release time $r_i$ from the registration
time and configured announcement lead, and obtains $d_i$
by adding the delivery budget to $r_i$. These timestamps
define the delivery window for capacity planning.
For segment-level delivery, the sender prioritizes
designated evidence units over supplementary units,
preserving source order within each group. Segments
are independently decodable and transmitted serially
without preemption.

Let $\mathcal{D}_i(t)$ denote the set of transmission
units whose reception has been confirmed to the scheduler
by time $t$. Evidence delivery is complete when
\begin{equation}
    C_i(t)=
    \mathbf{1}\left\{
        \exists k:E_i^{(k)}\subseteq\mathcal{D}_i(t)
    \right\},
    \label{eq:evidence_completion}
\end{equation}
where $\mathbf{1}\{\cdot\}$ is the indicator function.
The delivery budget excludes video preparation,
receiver-side decoding, and task inference.
Accordingly, $C_i(t)$ indicates evidence delivery
rather than the outcome of receiver-side task evaluation.

\subsubsection{Capacity Provisioning}

To estimate transmission demand, ViRAN selects a
sufficient evidence set with the smallest encoded size:
\begin{equation}
    E_i^\star \in \arg\min_{E\in\mathcal{E}_i}
    \sum_{S_{i,j}\in E}b_{i,j}^{\mathrm{enc}},
    \label{eq:min_evidence_set}
\end{equation}
where $b_{i,j}^{\mathrm{enc}}$ denotes the encoded size
of unit $S_{i,j}$. Ties favor the set whose last unit
occurs earliest in manifest order, followed by set order.
The selection is based on original encoded sizes rather
than remaining bytes. The remaining evidence demand is
\begin{equation}
    W_i(t)=(1-C_i(t))
    \sum_{S_{i,j}\in
    E_i^\star\setminus\mathcal{D}_i(t)}b_{i,j}(t).
    \label{eq:evidence_demand}
\end{equation}
For the current transmission unit, $b_{i,j}(t)$
subtracts the latest sender-reported byte count from
its encoded size when progress information is available.
Other unconfirmed units retain their full encoded sizes.

The scheduler considers tasks with positive remaining
demand whose planned release has occurred or falls
within a lookahead horizon, excluding completed,
expired, canceled, and inactive tasks. Their delivery
windows are
\begin{equation}
    [\max(t,r_i),d_i],\qquad t\leq d_i.
    \label{eq:delivery_window}
\end{equation}
Let $\mathcal{W}(t)$ contain candidate windows formed
by pairing their start times and deadlines, and
$\mathcal{I}_{u,v}(t)$ denote tasks whose delivery
windows lie entirely within $[u,v]$. The required
uplink rate in bits per second is estimated as
\begin{equation}
    R_{\mathrm{req}}(t)=
    \max_{[u,v]\in\mathcal{W}(t)}
    \frac{8\sum_{i\in\mathcal{I}_{u,v}(t)}W_i(t)}
    {\max(v-u,0.1\,\mathrm{s})},
    \label{eq:required_uplink_rate}
\end{equation}
with $R_{\mathrm{req}}(t)=0$ when $\mathcal{W}(t)$
is empty. The denominator is lower-bounded to avoid
division by near-zero window durations.

The foreground service rate under coverage-only
operation, $R_{\mathrm{cov}}(t)$, is estimated from
uplink physical resource block (PRB) utilization,
using configured fallback values when measurements
are unavailable. ViRAN takes the maximum of the two
latest coverage-cell readings and the capacity-cell
reading when the latter serves a UE. The service
rate is obtained by clipped linear interpolation
between light-load and congested service budgets,
with the congested budget scaled by
$2/\max(2,n_{\mathrm{cov}})$, where $n_{\mathrm{cov}}$
is the number of UEs attached to the coverage cell.

With fresh controller inputs and no control action,
startup, or cooldown in progress, ViRAN requests
activation when the coverage cell is active, the
capacity cell is inactive, and both
\begin{equation}
    \gamma R_{\mathrm{req}}(t)>R_{\mathrm{cov}}(t),
    \label{eq:capacity_trigger}
\end{equation}
and
\begin{equation}
    d_{\min}-t>T_{\mathrm{setup}},
    \label{eq:activation_feasibility}
\end{equation}
hold, where $\gamma$ is the rate margin, $d_{\min}$
is the earliest planned deadline among the considered
tasks, and $T_{\mathrm{setup}}$ is the configured
activation and handover wait. The actuator verifies
cell activation before handing over the background UE.
The slack condition accounts for control delays but
does not guarantee sufficient transmission time
after setup.

\subsubsection{Feedback-Driven Resource Release}

Verified receipts update $\mathcal{D}_i(t)$ and
$C_i(t)$, reducing $W_i(t)$ to zero upon delivery of
any sufficient evidence set. For segment-level delivery,
the implemented actuator initiates handback once all
registered tasks in the workload receive sufficient
evidence, without waiting for supplementary segments. For full-file delivery, the scheduler processes batched
receipts and reassesses capacity demand at burst
boundaries, including the next announced burst.
Early handback is permitted when
$\gamma R_{\mathrm{req}}(t)\leq R_{\mathrm{cov}}(t)$
and no transfer or deadline guard applies. The transfer
guard protects released tasks with active, incomplete
evidence transfers and valid leases, while the deadline
guard protects incomplete released tasks whose remaining
time does not exceed the handover and shutdown waits. Resource release uses the same coverage-only service
estimate as capacity provisioning. The actuator verifies
background-UE handback and confirms that no UEs remain
on the capacity cell before deactivation. Supplementary
segments can continue over the coverage cell.

\section{IMPLEMENTATION}
\label{sec:implementation}

\textbf{Video Preparation.}
We implement task intent-guided video context adaptation
on an inference server equipped with an NVIDIA RTX 4090
GPU. Qwen3.5-4B uses eight uniformly sampled frames
for category identification and up to 16 uniformly
sampled frames for trajectory selection, with synchronized
object crops at up to four sampling points. Grounding
review uses the same views with three additional evenly
spaced source--draft frame pairs. Context review compares
up to four aligned, evenly spaced decoded frame triplets
and returns a structured JSON recommendation with a
visual rationale. We use FFmpeg with libx264 to encode
the video candidates under identical H.264/AVC settings. Visual lessons are constructed from 32 development
requests on videos disjoint from the evaluation set.
BM25 retrieval supplies up to two valid lessons from
distinct source videos. Context evaluation memory is
constructed from 32 development requests and retrieves
at most one entry from another source video with a
similarity threshold of 0.25. Both memories remain
fixed during evaluation. For the MeViS workload, we
configure $\rho=0.32$ across all 80 requests before
passing the selected videos to the upload host.

\textbf{5G RAN Platform.}
Our testbed comprises a DNBBU4T4R-42 baseband unit
(BBU), two DNRU200M-2424 radio units (RUs), two
commercial ZTE 5G customer-premises equipment (CPE)
devices, and a 5G core-network server running
Ubuntu 22.04. Each RU supports NR operation in the
3.3--3.6~GHz frequency range with a rated transmit
power of $2\times500$~mW. Both cells operate in 5G
standalone (SA) mode on band n78, with PCI~116 serving
as the coverage cell and PCI~216 as the capacity cell.
The upload host runs Windows~11 on an Intel Core
Ultra~5 225H processor with 32~GB of RAM and connects
to the two CPEs through separate Ethernet interfaces.
One CPE serves as the foreground UE, while the other
generates competing uplink UDP traffic using iperf3
as the background UE. Both UEs access the coverage
cell when the capacity cell is inactive.

\textbf{RAN Scheduling and Actuation.}
We implement task evidence-driven RAN scheduling in
Python. The scheduler obtains task manifests,
transmission progress, and receiver receipts through
the application control interface and monitors uplink
PRB utilization through the O1 management interface.
The light-load and congested service budgets are
20 and 10.8~Mb/s at uplink PRB utilizations of 20\%
and 50\%, respectively, with a rate margin of
$\gamma=1.2$. The dual-cell video experiments use
$T_{\mathrm{setup}}=7.6$~s, native cell-state
information, and fallback PRB utilizations of 58\%
for the coverage cell and 62\% for the occupied
capacity cell. Cell activation, deactivation, and UE handovers are
executed through the base station's native management
interfaces. The actuator verifies cell activation
before offloading the background UE and confirms
handovers by reading the serving PCI. During resource
release, PCI~216 is deactivated after handback and
occupancy verification. The synchronization signal
block (SSB) power setting remains fixed throughout
the experiments.

\textbf{Video Delivery and Task Evaluation.}
The upload host registers task manifests containing
unit IDs, encoded sizes, SHA-256 digests, evidence sets,
and timing parameters. For segment-level delivery,
each transmission unit is an independently decodable
H.264/AVC MP4. Predefined annotations specify the
evidence sets and original temporal positions:
\textit{Snapshot} assigns a singleton set to each
eligible clip, whereas \textit{Temporal} specifies
a set of three action clips. Non-evidence baselines
transmit clips in source order. Videos are transmitted over HTTP through the existing
5G user plane. The receiver verifies file lengths and
SHA-256 digests and returns timestamped receipts to
update the scheduler's evidence delivery state.
Full-file experiments use four-video bursts, with
serial uploads in single-cell experiments and four
parallel uploads in dual-cell experiments. The
dual-cell scheduler makes decisions and processes
batched receipts at burst boundaries. We deploy Qwen3.5-4B at the receiver to assess task
evidence sufficiency using only the original task
intent and received decoded video, without access
to the source video, ground-truth annotations, or
method identity. 
\section{EVALUATIONS}
\label{sec:evaluation}

\subsection{Experiment Settings}
\label{sec:eval_setup}
\begin{figure}[t]
    \centering
    \includegraphics[width=0.9\columnwidth]{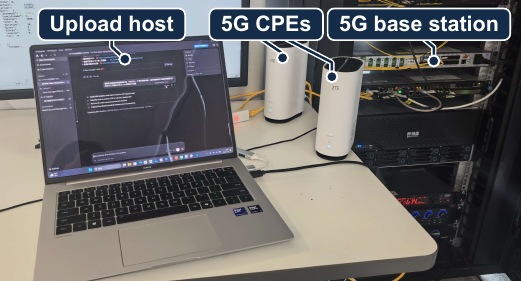}
    \caption{Physical two-cell 5G testbed.}
    \Description{The upload host, two commercial 5G CPEs,
    and the 5G base station.}
    \label{fig:testbed}
\end{figure}

We evaluate ViRAN on the two-cell 5G testbed shown
in Figure~\ref{fig:testbed}. We select 80 MeViS~\cite{mevis} requests that the
receiver-side VLM judges as satisfied using full videos.
This selection controls for the VLM's inherent limitations,
allowing us to assess the impact of video adaptation
on task evidence preservation. 

\paragraph{Video processing baselines.}
We compare ViRAN against six video processing baselines under identical H.264/AVC codec settings:
(i)~\textit{Full}, which transmits all original pixels without filtering;
(ii)~\textit{YOLOv8s}~\cite{yolov8}, which matches query nouns to COCO detections and retains the union of matching boxes;
(iii)~\textit{SAM3}~\cite{sam3}, which feeds the raw query directly to SAM3 without VLM reasoning or scene-context review;
(iv)~\textit{GMFlow}~\cite{gmflow}, which retains high-motion $16\times16$ tiles ranked by camera-compensated optical flow;
(v)~\textit{U$^2$-NetP}~\cite{u2net}, which retains top-scoring spatial saliency tiles per frame; and
(vi)~\textit{ViNet-S}~\cite{vinets}, which ranks tiles using temporal video-saliency maps under a fixed area budget.

\paragraph{RAN control policies.}
We compare ViRAN's closed-loop scheduler against four capacity-cell control policies:
(i)~\textit{FixedCoverage}, which keeps PCI~216 permanently off;
(ii)~\textit{AlwaysOn}, which keeps PCI~216 continuously active with background UEs offloaded;
(iii)~\textit{LoadOnly}, which toggles PCI~216 reactively from uplink PRB thresholds; and
(iv)~\textit{BytesOnly}, which provisions PCI~216 from total announced file bytes without semantic evidence or early release. Evaluation Metrics are listed as follows:

\begin{itemize}

\item \textbf{Payload Size (MB):} The total encoded video
size. Byte saving is calculated as the percentage reduction
in payload size relative to \textit{Full}.

\item \textbf{IoU (\%):} The intersection
over union between predicted and ground-truth bounding
boxes or segmentation masks, reported as Box IoU and
Mask IoU, respectively.

\item \textbf{Task Satisfaction Rate (TSR, \%):}
The percentage of requests judged satisfied by the
receiver-side Qwen3.5-4B~\cite{rel_qwen35model}, which
assesses whether task-relevant objects, attributes,
actions, and relationships can be verified from the
received video and original intent. Only satisfied
judgments count as successes, with all requests included
in the denominator. Eventual TSR ignores delivery time
constraints, while Deadline TSR additionally requires
timely evidence delivery.

\item \textbf{Semantic Efficiency (Tasks/MB):}
The number of satisfied tasks per megabyte of
transmitted video data.

\item \textbf{Delivery Latency (s):}
Video transfer time measures the interval from upload
start to confirmed reception. Burst latency measures
the time from burst release until all four videos are
received, while evidence latency measures the time
from task release until a sufficient evidence set
is received.

\item \textbf{Capacity Cell Active Time (s):}
The total duration for which the capacity cell remains
active. The duty cycle is the proportion of the
measurement period during which the cell is active.

\item \textbf{UE Handovers:}
The number of RRC handovers performed during the
measurement period.

\end{itemize}
\begin{figure*}[t]
  \centering
  \includegraphics[width=0.9\textwidth]{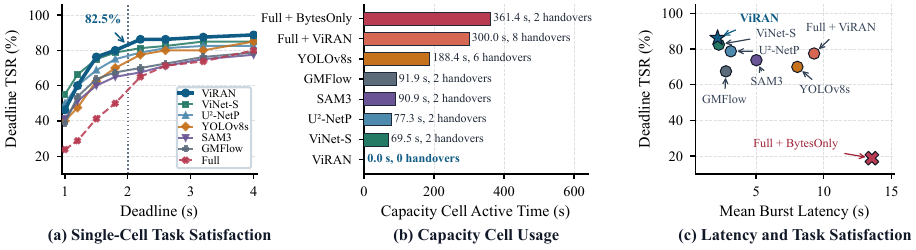}
  \caption{Task satisfaction, burst latency, and capacity-cell active time in the single-cell and dual-cell experiments.}
  \Description{Three panels show Deadline TSR versus deadline, capacity-cell active time and handover counts, and Deadline TSR versus mean burst latency.}
  \label{fig:eval_mevis80}
\end{figure*}

\begin{table*}[t]
\centering
\caption{End-to-end performance on 80 MeViS requests. In the dual-cell experiments, all methods except \textit{Full + BytesOnly} use ViRAN's RAN scheduler.}
\label{tab:e2e_mevis80}
\small
\renewcommand{\arraystretch}{0.92}
\setlength{\tabcolsep}{3.0pt}
\resizebox{\textwidth}{!}{%
\begin{tabular}{@{}lrrrrrrrrrrr@{}}
\toprule
& \multicolumn{5}{c}{Video Processing (80 Requests)} & \multicolumn{3}{c}{Single-Cell 5G (560 Videos)} & \multicolumn{3}{c}{Dual-Cell 5G (640 Videos)}\\
\cmidrule(lr){2-6}\cmidrule(lr){7-9}\cmidrule(l){10-12}
Method & Payload & Byte & Box / Mask & Eventual & Sem. Eff. & Burst Mean & Deadline & Deadline & Burst Mean & Deadline & Capacity Cell \\
       & Size (MB) & Saving (\%) & IoU (\%) & TSR (\%) & (Tasks/MB) & / P90 (s) & TSR@2.0s (\%) & TSR@2.5s (\%) & / P50 (s) & TSR@3.6s (\%) & Active Time (s)\\
\midrule
Full + BytesOnly & 85.24 & 0.00 & 49.26 / 44.50 & \textbf{100.00} & 0.94 & -- & -- & -- & 13.55 / 8.64 & 18.75 & 361.4 \\
Full & 85.24 & 0.00 & 49.26 / 44.50 & \textbf{100.00} & 0.94 & 4.01 / 6.45 & 56.25 & 71.25 & 9.29 / 2.34 & 77.50 & 300.0 \\
YOLOv8s & 62.49 & 26.68 & 44.79 / 39.16 & 95.00 & 1.22 & 3.16 / 7.41 & 75.00 & 80.00 & 8.05 / 1.47 & 70.00 & 188.4 \\
SAM3 & 44.60 & 47.68 & \textbf{50.91} / \textbf{46.30} & 80.00 & 1.44 & 2.24 / 3.24 & 65.00 & 70.00 & 5.02 / \textbf{1.18} & 73.75 & 90.9 \\
GMFlow & 32.55 & 61.82 & 26.60 / 19.65 & 80.00 & 1.97 & 1.91 / 2.78 & 67.50 & 71.25 & 2.77 / 2.16 & 67.50 & 91.9 \\
U$^2$-NetP & 30.15 & 64.63 & 30.23 / 24.51 & 87.50 & 2.32 & 1.97 / 2.51 & 75.00 & 80.00 & 3.13 / 2.29 & 78.75 & 77.3 \\
ViNet-S & 27.56 & 67.67 & 31.06 / 24.37 & 86.25 & 2.50 & \textbf{1.65} / 2.39 & 80.00 & 82.50 & 2.24 / 1.88 & 82.50 & 69.5 \\
\textbf{ViRAN} & \textbf{27.24} & \textbf{68.04} & 46.63 / 42.46 & 91.25 & \textbf{2.68} & 1.68 / \textbf{2.16} & \textbf{82.50} & \textbf{86.25} & \textbf{2.15} / 1.68 & \textbf{86.25} & \textbf{0.0} \\
\bottomrule
\end{tabular}%
}
\end{table*}

\begin{table}[t]
\centering
\caption{Context allocation under different byte budgets on 80 MeViS requests.}
\label{tab:operating}
\footnotesize
\renewcommand{\arraystretch}{0.92}
\setlength{\tabcolsep}{3.2pt}
\resizebox{\columnwidth}{!}{%
\begin{tabular}{@{}lrrrr@{}}
\toprule
Policy & Eventual TSR (\%) & Box/Mask IoU (\%)
& Payload Size (MB) & Byte Saving (\%) \\
\midrule
ROI only
& 88.75 & 43.4 / 38.4 & 24.13 & 71.69 \\
\textbf{68\% target (adopted)}
& \textbf{91.25} & \textbf{46.6 / 42.5}
& \textbf{27.24} & \textbf{68.04} \\
67\% target
& 91.25 & 46.1 / 41.3 & 28.03 & 67.12 \\
60\% target
& 92.50 & 47.4 / 43.6 & 34.01 & 60.11 \\
No budget constraint
& 93.75 & 50.0 / 46.1 & 43.07 & 49.47 \\
\bottomrule
\end{tabular}%
}
\end{table}

\subsection{End-to-End Performance}

\subsubsection{Payload Size and Task Satisfaction}

Table~\ref{tab:e2e_mevis80} compares the payload size,
localization accuracy, and task satisfaction of the video
processing methods. ViRAN reduces the payload size by 68.04\%
relative to \textit{Full} and achieves an Eventual TSR of
91.25\%. Its semantic efficiency of 2.68~tasks/MB is the
highest among the evaluated methods. Task-independent
methods such as \textit{GMFlow}, \textit{U$^2$-NetP}, and
\textit{ViNet-S} achieve comparable byte savings but have
mask IoUs below 25\%. Among task-aware methods, \textit{YOLOv8s}
achieves an Eventual TSR of 95.00\% but transmits 2.29 times
as much data as ViRAN. \textit{SAM3} achieves higher box
and mask IoUs than ViRAN, yet its Eventual TSR is 80.00\%,
illustrating that accurate localization alone does not ensure
task satisfaction. Table~\ref{tab:operating} compares context allocation under
different byte budgets with identical foreground regions and
encoding settings. Compared to ROI-only encoding, the adopted 68\% byte-saving
target retains scene context for 37 of 80 requests, improving
Eventual TSR and mask IoU by 2.50 and 4.1 percentage points,
respectively. Relaxing the target to 60\% or removing the
budget constraint requires an additional 6.77~MB or
15.83~MB to satisfy only one or two more tasks, respectively.

\subsubsection{Single-Cell 5G Delivery}

We transmit 560 encoded videos in 140 interleaved bursts of
four videos over the coverage cell under 48~Mb/s of competing
uplink UDP traffic. Within each burst, videos are uploaded
sequentially over a single TCP connection, with individual
delivery deadlines measured from burst release. Table~\ref{tab:e2e_mevis80} shows that
ViRAN reduces mean burst latency from 4.01 to 1.68~s relative
to \textit{Full} and achieves the lowest 90th-percentile
burst latency of 2.16~s. Although \textit{ViNet-S} has a
slightly lower mean burst latency, Figure~\ref{fig:eval_mevis80}(a)
shows that ViRAN achieves higher Deadline TSR at 2.0 and
2.5~s. Its TSRs of 82.50\% and 86.25\% exceed
\textit{Full} by 26.25 and 15.00 percentage points,
respectively.

\subsubsection{Dual-Cell 5G Delivery}
\begin{figure*}[t]
  \centering
  \includegraphics[width=0.9\textwidth]{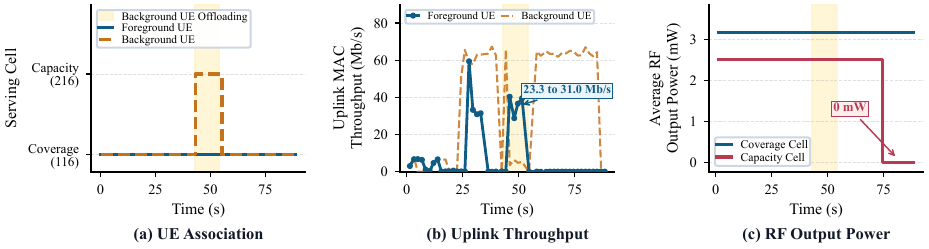}
  \caption{UE association, uplink throughput, and RF output power during capacity-cell control.}
  \Description{Three time-series plots show the serving cell of each UE, uplink MAC throughput, and RF output power of the two radio units.}
  \label{fig:eval_wireless}
\end{figure*}
\begin{figure*}[t]
  \centering
  \includegraphics[width=0.9\textwidth]{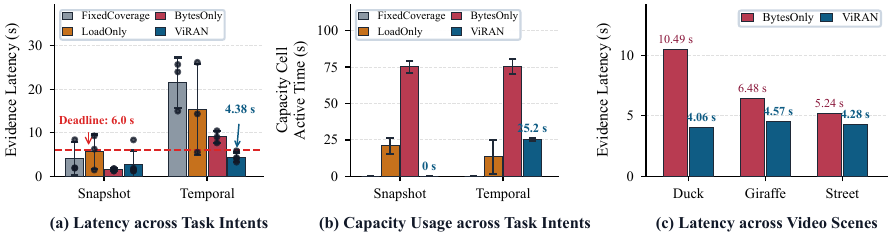}
  \caption{Evidence latency and capacity-cell active time across
task intents and video scenes (bars: mean; error bars:
SD; dots: individual trials).}
  \Description{Three panels compare evidence latency and capacity-cell active time for Snapshot and Temporal tasks and across three video scenes.}
  \label{fig:eval_intent_scene}
\end{figure*}
We evaluate seven video processing methods with ViRAN's
RAN scheduler over 20 four-video bursts per method,
using concurrent uploads under 48~Mb/s of competing
uplink traffic. The 3.6~s delivery deadline is measured
from actual burst launch, excluding preceding capacity
configuration and link checks, rather than from the
controller's planned release time.
\textit{Full + BytesOnly} provides a comparison of RAN
control policies under identical video payloads.
Table~\ref{tab:e2e_mevis80} shows that task evidence-driven
RAN scheduling increases Deadline TSR from 18.75\% to
77.50\%, while task intent-guided video context adaptation
further raises it to 86.25\%, yielding an overall gain
of 67.50 percentage points. Unlike \textit{BytesOnly},
which retains additional capacity after initial activation,
ViRAN releases it between bursts. With full-video
transmission under ViRAN's scheduler, all 60 requests
uploaded with the capacity cell inactive meet the deadline,
compared with 2 of 20 when it is active. The corresponding
median foreground SINRs are 37 and 15~dB, linking delivery
performance to capacity usage and co-channel interference. As shown in Figure~\ref{fig:eval_mevis80}(b), the six
video processing baselines under ViRAN's scheduler incur
69.5--300.0~s of capacity-cell active time and two to
eight handovers. In contrast, ViRAN requires neither
capacity-cell activation nor handovers, achieving the
highest Deadline TSR and lowest mean burst latency
of 2.15~s (Figure~\ref{fig:eval_mevis80}(c)).

\subsection{Evaluation of RAN Scheduling}
\label{sec:eval_wireless_intent}

\subsubsection{Capacity Control and UE Handover}

Figure~\ref{fig:eval_wireless} presents measurements during
background UE offloading and subsequent resource release. In Figure~\ref{fig:eval_wireless}(a), the background UE moves from
the coverage cell (PCI~116) to the capacity cell (PCI~216)
and returns before deactivation, while the foreground UE
remains connected to the coverage cell. Figure~\ref{fig:eval_wireless}(b) shows an
increase in foreground uplink MAC throughput from 23.32 to
31.01~Mb/s following the handover, a gain of 33.0\%. Figure~\ref{fig:eval_wireless}(c) shows that the
RF output power of the capacity cell falls to 0~mW after
deactivation, while the coverage cell remains active.

\subsubsection{Performance across Task Intents}

We evaluate two task types on the same four-segment
H.264/AVC video (7.2~MB in total) across 28 trials under
50--75~Mb/s of competing uplink UDP traffic.
The \textit{Snapshot} task requires any single segment
(1.8~MB), whereas the \textit{Temporal} task requires
three ordered action segments (5.4~MB).
Both tasks have a 6.0~s deadline.
Panels (a) and (b) of Figure~\ref{fig:eval_intent_scene}
compare evidence latency and capacity-cell active time.
For \textit{Snapshot}, \textit{BytesOnly} keeps the capacity
cell active for over 75~s, whereas ViRAN achieves a median
evidence latency of 1.55~s without activating the capacity
cell in any of the five trials. For \textit{Temporal},
ViRAN meets the deadline in all four trials and reduces
mean evidence latency from 9.07 to 4.38~s and mean
capacity-cell active time from 75.3 to 25.2~s relative to
\textit{BytesOnly}.

\subsubsection{Performance across Video Scenes}

We conduct 12 trials across three video scenes, \textit{Duck},
\textit{Giraffe}, and \textit{Street}, under 75~Mb/s of
competing uplink traffic. For \textit{Snapshot}, ViRAN achieves
evidence latencies of 1.20--1.58~s without activating the
capacity cell, while \textit{BytesOnly} keeps it active for
approximately 80~s. Figure~\ref{fig:eval_intent_scene}(c)
compares the two methods for \textit{Temporal}. ViRAN
achieves evidence latencies of 4.06--4.57~s and reduces
capacity-cell active time by 60.8--67.8\% relative to
\textit{BytesOnly} across the three scenes.

\subsection{Ablation Study and Interference Analysis}
\label{sec:eval_ablation_nearfar}

\subsubsection{Effect of Historical Memory}

Table~\ref{tab:video_ablation} evaluates the two memories
introduced in Section~\ref{sec:video_adaptation} using videos
decoded after 5G transmission. Removing visual lessons
reduces foreground coverage and Eventual TSR by 1.60
and 2.50 percentage points, respectively. Removing the
context evaluation memory and its similarity term $s_i$
in Eq.~\eqref{eq:priority} reduces Eventual TSR and mask
IoU by 3.75 and 1.65 percentage points, respectively.
Removing both memories further reduces Eventual TSR
to 85.00\%.

\begin{table}[t]
\centering
\caption{Effect of historical memory on visual context adaptation after 5G transmission.}
\label{tab:video_ablation}
\footnotesize
\renewcommand{\arraystretch}{0.92}
\setlength{\tabcolsep}{2.8pt}
\resizebox{\columnwidth}{!}{%
\begin{tabular}{@{}lrrrr@{}}
\toprule
Method & Eventual TSR (\%) & Foreground Coverage (\%) & Box IoU (\%) & Mask IoU (\%) \\
\midrule
\textbf{ViRAN} & \textbf{91.25 (73/80)} & \textbf{86.62} & \textbf{46.63} & \textbf{42.46} \\
w/o Visual Lessons & 88.75 (71/80) & 85.02 & 45.71 & 41.16 \\
w/o Context Evaluation Memory and $s_i$ & 87.50 (70/80) & 86.01 & 45.35 & 40.81 \\
w/o Both Memories & 85.00 (68/80) & 85.07 & 44.78 & 40.10 \\
\bottomrule
\end{tabular}%
}
\end{table}
\begin{figure*}[t]
  \centering
  \includegraphics[width=0.9\textwidth]{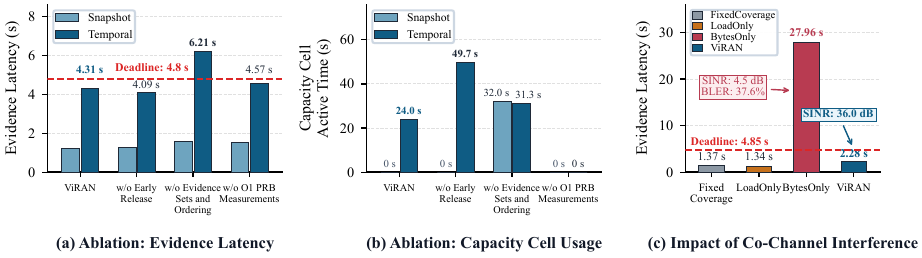}
  \caption{Effect of RAN scheduling components and co-channel interference on task delivery.}
  \Description{The first two panels compare evidence latency and capacity-cell active time under scheduler ablations. The third compares evidence latency under co-channel operation.}
  \label{fig:eval_ablation_nearfar}
\end{figure*}
\subsubsection{Ablation of RAN Scheduling}

We ablate task evidence-driven RAN scheduling under
68~Mb/s of competing uplink traffic and a 4.8~s deadline.
Panels (a) and (b) of Figure~\ref{fig:eval_ablation_nearfar}
compare evidence latency and capacity-cell active time. ViRAN meets
both task deadlines and keeps the capacity cell inactive
for \textit{Snapshot}. Disabling feedback-driven resource
release increases the active time for \textit{Temporal}
from 24.0 to 49.7~s. Removing task evidence sets and segment
prioritization activates the capacity cell for 32.0~s on
\textit{Snapshot} and increases \textit{Temporal} evidence
latency to 6.21~s, missing its deadline. Without current O1
PRB measurements, \textit{Temporal} still meets the deadline
but its margin decreases to 0.23~s.

\subsubsection{Co-Channel Interference}

Figure~\ref{fig:eval_ablation_nearfar}(c) compares the RAN
policies under co-channel operation on band n78, with
62~Mb/s of competing uplink traffic and a 4.85~s deadline.
For \textit{Snapshot}, capacity-cell activation under
\textit{BytesOnly} is accompanied by a decrease in foreground SINR from 36.0 to
4.5~dB, an uplink BLER of 37.6\%, and
an evidence latency of 27.96~s. ViRAN keeps the capacity
cell inactive and delivers the required evidence in 2.28~s
with a SINR of 36.0--36.5~dB. Both \textit{FixedCoverage}
and \textit{LoadOnly} also meet this deadline.

\subsection{System Overhead}
\label{sec:eval_scale_overhead}

\begin{table}[t]
\centering
\caption{Scheduling, signaling, and RAN control overhead.
Scheduler updates report P50/P99; O1 reporting
and RAN control delays report mean/P50/P95.}
\label{tab:overhead}
\footnotesize
\renewcommand{\arraystretch}{0.92}
\setlength{\tabcolsep}{3.0pt}
\resizebox{\columnwidth}{!}{%
\begin{tabular}{@{}lrrr@{}}
\toprule
Operation & $N$ & Mean / P50 & P95 / P99 \\
\midrule
Scheduler update (10 tasks, 10.6~KB) & 1,000 & 0.32~ms & 0.55~ms \\
Scheduler update (50 tasks, 51.8~KB) & 1,000 & 1.59~ms & 2.62~ms \\
Scheduler update (200 tasks, 206.6~KB) & 1,000 & 6.89~ms & 25.74~ms \\
Control signaling & 80 & 1.415~KB & 0.42\% of payload \\
\midrule
O1 reporting interval & 325 & 9.09 / 7.51~s & 13.36~s \\
Capacity-cell activation & 25 & 4.05 / 3.92~s & 6.11~s \\
Handover to capacity cell & 25 & 3.65 / 3.54~s & 4.53~s \\
Handover to coverage cell & 24 & 3.70 / 3.43~s & 4.00~s \\
Capacity-cell deactivation & 24 & 3.86 / 3.87~s & 4.24~s \\
\bottomrule
\end{tabular}%
}
\end{table}

Table~\ref{tab:overhead} summarizes system overhead.
Median scheduling time increases from 0.32 to 6.89~ms
for 10--200 tasks. Task manifests and receiver receipts
average 1.415~KB per task, accounting for 0.42\% of
ViRAN's video payload. The mean O1 reporting interval,
capacity-cell activation delay, and handover delay to
the capacity cell are 9.09, 4.05, and 3.65~s, respectively.

ViRAN reduces mean per-video post-encoding latency from
3.79~s for \textit{Full} to 3.05~s, including 0.41~s
for transfer, 0.10~s for decoding, and 2.55~s for
receiver-side VLM inference. Sender-side candidate
review and context encoding take 4.58 and 1.96~s
on average, respectively.

\begin{figure*}[t]
  \centering
  \includegraphics[width=0.91\textwidth]{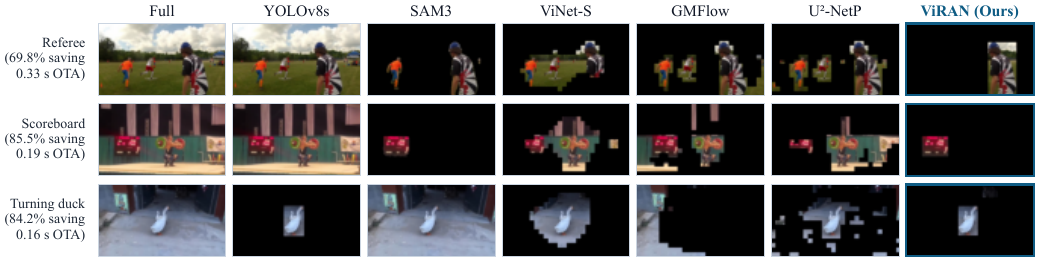}
  \caption{Representative decoded frames from three MeViS requests after 5G transmission.}
  \Description{A three-by-seven grid compares the Referee, Scoreboard, and Turning duck requests across the seven video processing methods.}
  \label{fig:eval_case_study}
\end{figure*}

\subsection{Case Study}
\label{sec:eval_case_study}

Figure~\ref{fig:eval_case_study} compares decoded frames
after 5G transmission for three MeViS requests. In
\textit{Referee}, YOLOv8s and SAM3 retain unrelated
players, while ViRAN isolates the striped referee.
In \textit{Scoreboard}, motion and saliency methods
retain the moving weightlifter, whereas ViRAN preserves
the score display. In \textit{Turning duck}, SAM3
retains the entire scene and GMFlow omits the target
duck, while ViRAN preserves the duck with little
background content. Across the three requests, ViRAN
achieves byte savings of 69.8\%, 85.5\%, and 84.2\%,
respectively, with per-video upload-to-receipt times below 0.34~s.
These examples illustrate the ability of task intent-guided video context adaptation to preserve relevant visual
information while reducing transmission overhead.

\section{RELATED WORK}
\label{sec:related}

\noindent\textbf{Semantic and Task-Oriented Wireless Communication.}
Semantic communication shifts the focus from signal
reconstruction to task-relevant information
preservation~\cite{xie_semcom,gunduz_semcom}.
Deep joint source-channel coding methods such as
DeepWiVe~\cite{deepwive} adapt video coding to channel
conditions but require matched neural transceivers,
complicating deployment over existing cellular stacks.
Recent LLM-based approaches, such as Li
et al.~\cite{li2026agentic}, configure coupled
physical-layer modules according to channel states
and user intents. However, task-relevant video
content selection and its coordination with RAN
resource management remain underexplored.

\noindent\textbf{RAN Resource Management.}
Base-station sleep mechanisms adapt network capacity
to traffic load~\cite{cell_sleep}, while programmable
RAN platforms such as FlexRIC~\cite{flexric} and
ColO-RAN~\cite{coloran} enable flexible network
monitoring and control. Edge video analytics systems
adapt transmission through selective filtering,
adaptive streaming, and server
feedback~\cite{glimpse,vigil,awstream,reducto,dds,elf,earmapping}.
ARMA~\cite{arma} coordinates application and RAN
schedulers to satisfy end-to-end latency requirements
in live video analytics. However, existing coordination
primarily focuses on delivery and processing latency,
overlooking task-dependent evidence requirements
and their implications for radio resource demands.

\noindent\textbf{Video Grounding and Memory.}
MeViS benchmarks language-guided video
segmentation based on appearance and motion~\cite{mevis}, while
VideoLISA~\cite{rel_videolisa}, Sa2VA~\cite{rel_sa2va},
DeRVOS~\cite{rel_dervos}, AgentRVOS~\cite{rel_agentrvos},
and STVG-R1~\cite{rel_stvgr1} advance temporal grounding.
Qwen3.5-4B~\cite{rel_qwen35model}, SAM3~\cite{sam3}, and
Set-of-Mark prompting~\cite{som} support multimodal
reasoning, instance tracking, and visual referencing.
Retrieval-augmented generation~\cite{rag} incorporates
external knowledge into model reasoning, while
Reflexion~\cite{reflexion} and
ReasoningBank~\cite{reasoningbank} extract reusable
experience to improve subsequent decisions.
However, accurate object grounding alone cannot
determine which scene context is necessary for
task completion under a limited byte budget.
\section{CONCLUSION}
\label{sec:conclusion}

In this paper, we proposed and implemented ViRAN, a
task-driven RAN system for video communication that
consists of two core methods: task intent-guided video context adaptation and task evidence-driven RAN scheduling.
ViRAN employs a vision-language agent to identify and
track task-relevant objects and adaptively preserve scene
context according to task intent within a given byte budget.
Based on the resulting task-specific transmission
requirements, the RAN scheduler dynamically controls
cell activation, deactivation, and UE handovers according
to network conditions and evidence delivery status.
ViRAN supports standard H.264/AVC encoding and operates
over existing 5G infrastructure. Experiments show that ViRAN reduces the
payload size by 68.04\% while achieving an Eventual TSR
of 91.25\%. In the dual-cell experiments, ViRAN achieves
a Deadline TSR of 86.25\%, exceeding
\textit{Full + BytesOnly} by 67.50 percentage points,
without activating the capacity cell.
\begin{acks}
This work was supported in part by the National Key R\&D
Program of China under Grant 2024YFE0200802, the National
Natural Science Foundation of China (NSFC) under Grants
62293481 and 62571487, and the Zhejiang Provincial
Natural Science Foundation of China under Grant
LZ25F010001.
\end{acks}
\clearpage
\label{page:references-start}
\bibliographystyle{ACM-Reference-Format}
\bibliography{references}
\end{document}